\documentclass{article}
\usepackage{microtype,graphicx,booktabs}
\usepackage{xurl,hyperref}
\usepackage[preprint]{icml2027}
\usepackage{amsmath,amssymb,mathtools,amsthm}
\usepackage{array,longtable}
\theoremstyle{plain}

\newcommand{\AP}{\ensuremath{\mathrm{AP}_{3\mathrm D}}}

\icmltitlerunning{Looking Again at Monocular 3D Detection}
\renewcommand{\today}{December 12, 2026}
\makeatletter
\renewcommand{\printAffiliationsAndNotice}[1]{%
  \global\icml@noticeprintedtrue
  \begingroup\renewcommand{\thefootnote}{}%
  \footnotetext{Correspondence: \href{mailto:jiashuyang827@gmail.com}{jiashuyang827@gmail.com}.\\
  \textit{Preprint. \today.}}\endgroup}
\makeatother
\hypersetup{pdftitle={Looking Again at Monocular 3D Detection: A Controlled Study of Test-Time Augmentation},pdfauthor={Jiashu Yang},pdfsubject={Preprint: empirical analysis of repeated observations in monocular 3D detection}}
\begin{document}
\twocolumn[{
\icmltitle{Looking Again at Monocular 3D Detection:\texorpdfstring{\\}{ }A Controlled Study of Test-Time Augmentation}
\begin{icmlauthorlist}
\icmlauthor{Jiashu Yang}{}
\end{icmlauthorlist}
\icmlcorrespondingauthor{Jiashu Yang}{jiashuyang827@gmail.com}
\icmlkeywords{monocular 3D detection, test-time augmentation, prediction aggregation, structured prediction}
\vskip 0.06in
\begin{minipage}{\textwidth}
\centering
\includegraphics[width=\textwidth]{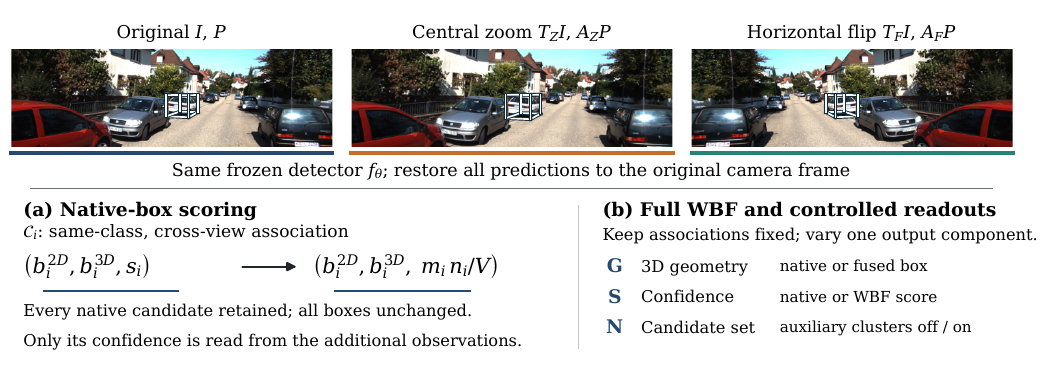}
\captionof{figure}{\textbf{Extra observations can replace predictions or reassess existing ones.} One frozen detector processes the original image, a central zoom, and a reflection. Restored predictions enter a common association procedure. Complete fusion changes geometry, scores, and coverage; strict score-only evaluation keeps every native 2D and 3D box. Two-view controls omit one auxiliary input. KITTI frame 000008 and a projected annotation illustrate the transformations; they are not model outputs~\citep{kitti}.}
\label{fig:method}
\end{minipage}
\vskip 0.15in
}]
\printAffiliationsAndNotice{}

\begin{abstract}
An ensemble's AP gain does not identify whether its boxes, confidence ordering, or candidate coverage improved. We study test-time augmentation for monocular 3D detection by comparing complete weighted box fusion (WBF) with rescoring of unchanged native predictions. With dynamic WBF association, standard confidence aggregation improves Car AP by 0.23 points across seven KITTI development checkpoints and by 1.05 points in an initially locked external nuScenes experiment, while nuScenes all-class mAP falls by 0.41 points. The external positive point gain is absent under a retrospective fixed-anchor control, whose interval includes zero. This contrast exposes dependence on association, including coverage and support composition. On nuScenes, positive score-factor interactions coexist with harmful TP--FP reordering. On KITTI, greater support accompanies better original quality and larger mean IoU updates, without establishing a consistent threshold-crossing advantage. These findings support evaluating confidence revision, geometric replacement, and candidate inclusion separately. The contribution is a controlled empirical characterization of existing aggregation, not a new scoring algorithm.

\end{abstract}

\section{Introduction}
\label{sec:introduction}

Monocular 3D object detection is widely studied for camera-based autonomous driving because it estimates object locations, dimensions, and orientations from a single image~\citep{kitti,nuscenes}. It is commonly formulated as set prediction, $\widehat{\mathcal B}=f_\theta(I,P)$: an image $I$ and camera projection $P$ determine a set of scored three-dimensional boxes. Each prediction must answer both \emph{where an object is} and \emph{how confidently it should be reported}. The geometric inverse problem is underconstrained, while the evaluation additionally depends on confidence ordering and candidate selection.

Learning-based solutions address this problem through complementary strategies. Geometric formulations combine projected extent with object dimensions; depth pretraining supplies metric cues; depth-guided transformers integrate them into object representations; and alignment objectives constrain predicted geometry during training~\citep{mousavian,gupnet,dd3d,monodetr,monodgp,span}. Test-time augmentation (TTA) offers another route: evaluate transformed versions of the same photograph with a frozen detector, restore common coordinates, and aggregate the predictions~\citep{dd3d,fcos3d,tta,wbf}. This trades additional computation for repeated evidence without changing the model weights.

However, a higher ensemble AP does not by itself explain what the repeated observations improved. Weighted box fusion (WBF) updates coordinates, confidence, and candidate coverage together~\citep{wbf}. Even reported localization errors can fall while every output box stays unchanged: rescoring alters the matches and recall levels used to aggregate nuScenes TP errors~\citep{nuscenesdevkit}. Comparing complete pipelines therefore cannot identify whether individual boxes improved, their ranking changed, or additional candidates increased recall.

Existing detection rescoring already improves AP without replacing boxes~\citep{pato2020seeing,peng2021uncertainty}. Our evaluation starts from the observation that \emph{replacing a prediction and reassessing it are different decisions}. An auxiliary observation can provide useful evidence about an existing box even when accepting the auxiliary box would be harmful. We therefore ask: can repeated observations improve official detection AP while every native candidate and all its non-score fields remain fixed? Figure~\ref{fig:method} shows this controlled readout. Standard WBF supplies the score; complementary geometry, score, and coverage interventions connect the fixed-output comparison to complete fusion.

The studied Car settings show this effect. Across seven released KITTI checkpoints, complete original--zoom--reflection fusion gains 0.78 AP on the development set; keeping native geometry fixed gains 0.23 AP. The initially locked nuScenes experiment gains 1.05 Car AP over the same 421,566 native predictions. Both use dynamic WBF association. Retrospective fixed-anchor association has no confirmed external Car gain, locating a boundary of the observed scoring benefit.

The controls reveal that useful confidence evidence is not a universal correction signal. Across nuScenes classes, positive AP interactions coexist with worse ordering and lower mean AP. On KITTI, stronger view support accompanies higher original quality and greater mean IoU improvement, yet does not establish a consistent rescue advantage. Association counts alone also fail to determine the ranking outcome. KITTI provides development evidence; the initial external recipe and Car endpoint were fixed before evaluation, while later mechanisms are studied retrospectively.

The main contributions are twofold:
\begin{itemize}
    \item \textbf{A controlled decomposition of repeated inference.} Fixed-output rescoring and factorial interventions separate confidence revision from geometric replacement and candidate inclusion, using the existing WBF rule rather than introducing a new aggregation algorithm.
    \item \textbf{Evidence about when confidence and geometry diverge.} Across seven KITTI checkpoints and an external nuScenes detector, classwise ranking, initial-quality stratification, and controlled association distinguish reliable predictions, useful score changes, and geometric corrections.
\end{itemize}

Sections~\ref{sec:related}--\ref{sec:analysis} cover prior work, evaluation design, and score analysis. Section~\ref{sec:experiments} presents the evidence and Section~\ref{sec:limitations} its limitations. The appendix records additional controls, implementation checks, and selected unsuccessful training explorations.

\section{Related Work}
\label{sec:related}

\paragraph{Learning monocular metric geometry.}
Geometric formulations combine visual recognition, projected extent, category dimensions, and orientation~\citep{mousavian,gupnet}. Depth pretraining supplies geometric supervision, while depth-guided transformers integrate image and depth information~\citep{dd3d,monodetr,monodgp}. Camera conditioning, inter-attribute prediction, complementary depth, and spatial--projection alignment address different sources of geometric error~\citep{monoia,monocop,monocd,span}. Distillation reduces model cost~\citep{lead}. We report parameter count and extra inference separately.

\paragraph{Transformations, aggregation, and adaptation.}
Image transforms must respect camera geometry~\citep{lian,deviant}. DD3D reports a KITTI BEV benefit from resizing and reflection, but none on nuScenes~\citep{dd3d}. FCOS3D supplies our head-level flip baseline~\citep{fcos3d}. WBF already covers single-model TTA and 3D applications; its comparison with non-maximum weighted fusion distinguishes dynamic representatives from highest-score references and updated from unchanged confidence~\citep{wbf}. Our fixed-output control additionally preserves every native candidate and all non-score fields while measuring those association choices. Inputs transform one photograph. MonoTTA and DUO instead adapt detector parameters under test-time shifts~\citep{monotta,hu2025duo}; our detector weights remain fixed.

\paragraph{Rescoring and reliability assessment.}
Improving AP without changing detected boxes has direct precedents. Contextual rescoring learns new confidences from an existing detection set~\citep{pato2020seeing}. Monte Carlo dropout has also been used to estimate YOLOv3 uncertainty and calibrate detection confidence~\citep{peng2021uncertainty}. Transformation-based confidence, learned TTA aggregation, detection uncertainty, and consensus monitoring extend this evidence across settings~\citep{bahat,tta,magalhaes2023tta,manoharan2025ccs}. We examine these established ideas through controlled output comparisons in monocular 3D detection: complete fusion versus fixed-box scoring, followed by association, budget, and class controls. Detection-error decomposition provides a related evaluation perspective~\citep{tide}; learned 3D-hypothesis verification changes geometry itself~\citep{monoxiver}. The contribution is the controlled measurement of these decisions and their limits, not the first use of rescoring or a new reliability estimator.

\section{Separating Output Decisions}
\label{sec:protocol}

\subsection{Fix the Hypotheses, Change Their Scores}
The central readout retains every original candidate, its native rectangle and cuboid, and all non-score fields; auxiliary-only clusters are excluded. Let $s_0$ be native confidence, $m$ the mean confidence of associated members, and $h=n/V$ their fraction of the $V$ input views. We compare
\begin{equation}
 s_{00}=s_0,\quad s_{10}=m,\quad
 s_{01}=s_0h,\quad s_{11}=mh.
 \label{eq:score_four}
\end{equation}
Membership is fixed within a comparison. Geometry is frozen at the output; association still uses predicted 3D IoU. KITTI also independently reclusters at $\tau_c\in\{0.30,0.50,0.70\}$, with detection evaluation always at 0.70.

In nuScenes the native set is frozen after cross-camera NMS and top-$K$. Its 421,566 candidates retain identity, class, position, dimensions, heading, velocity, and attributes; only \texttt{detection\_score} changes, without subsequent selection. Support counts O/Z/F from one physical camera. Complete Mixed instead fuses before cross-camera postprocessing.

\subsection{Camera-Consistent Inputs}
For a frozen detector $f_\theta(I,P)$, an image transform $A_g$, and the decoder's camera-frame convention $H_g$, we write
\begin{equation}
 P_g=A_gPH_g^{-1},\qquad
 \widehat{\mathcal B}_g=\mathcal R_g f_\theta(T_g I,P_g).
 \label{eq:coordinate}
\end{equation}
The map $\mathcal R_g$ restores image coordinates and the original camera frame; $H_g$ is identity when the decoder already uses that frame.

Mixed uses original ($O$), central $1.10\times$ zoom ($Z$), and horizontal reflection ($F$). The center and scale are deterministic. This recipe was retained after KITTI exploration of larger scales, including 1.20 and 1.30, and then fixed for the initial nuScenes evaluation. The third-view conclusions concern this recipe. Zoom uses continuous affine bilinear sampling; reflection uses $u'=W-1-u$ at actual width $W$. Adapters synchronize calibration, decoded locations, and angles. KITTI reflection restoration negates camera $X$, preserves $Y,Z$ and dimensions, and maps yaw by $\theta\mapsto\operatorname{wrap}_{2\pi}(\pi-\theta)$. MonoIA rounds fitted input dimensions before padding. All inputs represent one photograph; nuScenes applies them within each physical camera.

\subsection{Prediction Fusion}
We adapt WBF to oriented 3D cuboids~\citep{wbf}. Within each class, predictions enter in stable descending confidence order. Each joins the eligible cluster with greatest oriented 3D IoU above $\tau_c=0.50$, or creates a new cluster. Each view contributes at most one member. The representative updates after insertion. Every policy reconstructs clusters from its actual inputs, including the two-view controls.

For cluster $\mathcal C$ with $n$ members, set $\omega_j=s_j/\sum_{k\in\mathcal C}s_k$, using $1/n$ if the sum vanishes. Positions, dimensions, and image rectangles are averaged:
\begin{equation}
 \bar{\mathbf t}=\sum_j\omega_j\mathbf t_j,\quad
 \bar{\mathbf d}=\sum_j\omega_j\mathbf d_j,\quad
 \bar{\mathbf b}=\sum_j\omega_j\mathbf b_j.
 \label{eq:fusion}
\end{equation}
KITTI uses bottom-center $\mathbf t=(x,y^{\rm bottom},z)$ and dimensions $(h,w,l)$. Averaging height and location with identical weights commutes with conversion to geometric centers. With first-member reference $\theta_r$, orientation is
\begin{equation}
 \bar\theta=\operatorname{wrap}_{2\pi}\!\left(
 \theta_r+\sum_j\omega_j\operatorname{wrap}_{\pi}(\theta_j-\theta_r)
 \right),
 \label{eq:orientation}
\end{equation}
where $\operatorname{wrap}_L(a)=((a+L/2)\bmod L)-L/2$. This $\pi$ symmetry applies to KITTI cuboids. The nuScenes adapter preserves directed headings; velocity and attributes come from the native member when present, otherwise the highest-scoring member.

For $V$ input views, cluster confidence is
\begin{equation}
 \bar s_{\mathcal C}
 =\frac{\sum_{j\in\mathcal C}s_j}{V}
 =\underbrace{\frac1n\sum_{j\in\mathcal C}s_j}_{m}
  \underbrace{\frac nV}_{h}.
 \label{eq:score}
\end{equation}
This existing WBF score under equal-view, one-member-per-view conventions factors into mean $m$ and support $h$. Missing members contribute zero. Support reflects availability, crop visibility, and confidence-ordered geometric matching, rather than a calibrated probability. Native uses its original output without fusion.

\subsection{Connect Scoring to Complete Fusion}
\paragraph{Geometry, score, and coverage.}
For KITTI Mixed, clusters, geometry weights, and fused 2D rectangles remain fixed. In native-containing clusters, $G$ chooses native or fused 3D geometry and $S$ native or WBF confidence. Switch $N$ includes auxiliary-only clusters with their WBF geometry and score. The eight $E_{GSN}$ readouts trigger no reclustering, filtering, or top-$K$ after the switches are applied. All-on reproduces Mixed; all-off differs from Native only through the common fused rectangle (Appendix~\ref{app:mixed}).

\paragraph{Correspondence controls.}
B1 permutes auxiliary confidences across scenes while preserving native $s_0$, support, memberships, and output boxes. Strata use native-score bins, predicted distance, crop coverage, class, and transform; nuScenes also fixes camera channel. B2 permutes final $mh$ without conditioning on support, additionally disturbing within-bin native ordering. Five fixed seeds assess sensitivity; seed 0 receives paired intervals. Both controls rerun official matching after rescoring. Infeasible cross-scene assignments remain unchanged after prescribed adjacent-score-bin merging. The KITTI 2D variant processes same-class edges above IoU 0.50 in descending overlap, breaks ties by stable candidate IDs, and greedily accepts one-to-one pairs separately per auxiliary view. It changes both metric and assignment. Ground truth enters evaluation and diagnostics, never score construction or permutation strata (Appendix~\ref{app:followup}).

\section{Interpreting the Interventions}
\label{sec:analysis}

\paragraph{Fixed boxes isolate score-dependent evaluation.}
Let $\mathcal A(\mathcal B_0,\mathbf s)$ be official AP for native boxes $\mathcal B_0$ and scores $\mathbf s$. The strict intervention and factorial interaction are
\begin{align}
 \Delta_{\rm score}&=\mathcal A_{11}-\mathcal A_{00},
 \label{eq:rank_intervention}\\
 \mathcal I&=\mathcal A_{11}-\mathcal A_{10}-\mathcal A_{01}+\mathcal A_{00},
 \label{eq:score_interaction}
\end{align}
where $\mathcal A_{ab}=\mathcal A(\mathcal B_0,\mathbf s_{ab})$. Consequently,
\begin{equation}
 \Delta_{\rm score}=(\mathcal A_{10}-\mathcal A_{00})
 +(\mathcal A_{01}-\mathcal A_{00})+\mathcal I.
 \label{eq:net_interaction}
\end{equation}
Positive interaction need not imply a net gain. It describes AP-scale non-additivity, not independence of information sources. Official matching is rerun; AP can change with or without changes to individual TP/FP identities.

\paragraph{Support changes cross-group ordering.}
For same-class candidates $i,k$, WBF orders $n_i m_i>n_k m_k$. Multiplication by $n/V$ preserves order and ties within a fixed-support group. The common $V$ cannot itself improve AP. An additional view may reverse an ordering when its added score difference outweighs the existing gap; actual budget comparisons also reconstruct memberships.

\paragraph{Separate rank changes from matching changes.}
For each nuScenes distance threshold, we freeze labels from native official matching and evaluate every score against those same labels. Let $r_s(i,j)$ be 1, $1/2$, or 0 when a fixed TP $i$ has a higher, equal, or lower score than a fixed FP $j$. If $B$ and $H$ sum the positive and negative changes in $r_s$ between two scores,
\begin{equation}
 \Delta\operatorname{AUC}=100\,\frac{B-H}{N_{\rm TP}N_{\rm FP}}.
 \label{eq:pair_auc}
\end{equation}
Pairs span all samples of a class. Each distance threshold is analyzed separately before averaging. We also rerun official matching and track candidate and GT identities. Fixed labels depend on native duplicate resolution; AUC weights pairs differently from AP. These are complementary diagnostics, not an additive AP decomposition.

\paragraph{Reliability and correction use different outcomes.}
For fixed candidate--GT identities, let $q_0,q_F$ be native and fused 3D IoU. Native qualification $\mathbf 1[q_0\ge0.70]$ is compared at similar observable scores, distances, and crop coverage. Correction analysis additionally stratifies initial $q_0$: rescue applies only to $q_0<0.70$, damage only to $q_0\ge0.70$. This separates the opportunity to improve from the possibility of harming an already qualifying box.

\section{Experiments}
\label{sec:experiments}

\begin{figure*}[t]
\centering
\includegraphics[width=\textwidth]{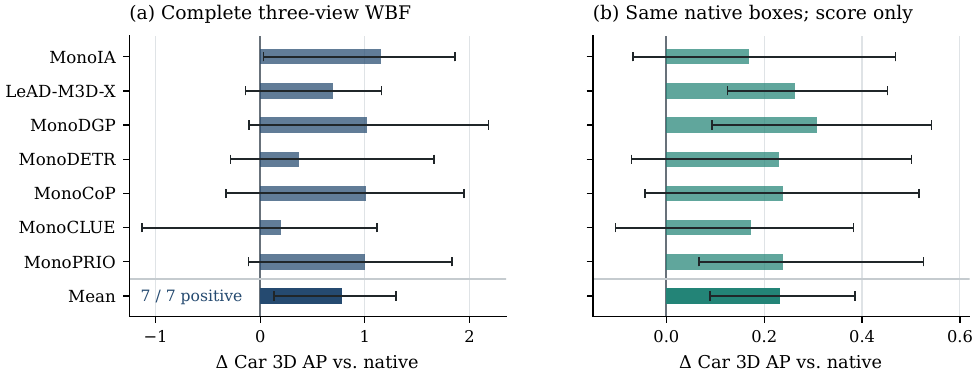}
\caption{\textbf{Car AP gains do not require replacing 3D geometry.} KITTI Car 3D AP R40 Moderate versus Native: (a) complete three-view WBF; (b) fixed native candidates and 2D/3D boxes, WBF scores. All seven score-only point estimates are positive; three individual intervals exclude zero. Whiskers show scene-paired 95\% intervals; means use shared draws. Panels use different scales and are not additive.}
\label{fig:main}
\end{figure*}
\begin{table*}[t]
\caption{\textbf{Weaker auxiliary predictions can still improve the joint output.} KITTI Val Car $\AP$ R40, Moderate, IoU 0.70. $O$ is the original image, $Z$ is the fixed $1.10\times$ crop, and $F$ is horizontal reflection. Each single view uses its own candidates and scores. Each multi-view policy constructs its own clusters. Bold denotes the highest point estimate among these six policies, not a significance claim.}
\label{tab:main}\centering\small
\begin{tabular*}{\textwidth}{@{\extracolsep{\fill}}lrrrrrrr@{}}
\toprule
Detector & Params (M) & $O$ & $Z$ only & $F$ only & $O+Z$ & $O+F$ & Mixed\\
Passes & & 1 & 1 & 1 & 2 & 2 & 3\\
\midrule
MonoIA~\citep{monoia} & 42.67 & 24.46 & 23.86 & 24.08 & 24.85 & \textbf{25.89} & 25.62 \\
LeAD-M3D-X$^\dagger$~\citep{lead} & 41.39 & 22.97 & 22.70 & 22.40 & 23.55 & 22.92 & \textbf{23.66} \\
MonoDGP~\citep{monodgp} & 42.16 & 22.50 & 19.76 & 22.02 & 22.71 & \textbf{23.58} & 23.52 \\
MonoDETR~\citep{monodetr} & 37.68 & 20.78 & 18.44 & 19.55 & 20.65 & \textbf{21.61} & 21.15 \\
MonoCoP~\citep{monocop} & 42.53 & 24.05 & 22.06 & 22.92 & 24.05 & 24.49 & \textbf{25.06} \\
MonoCLUE~\citep{monoclu} & 44.17 & 24.05 & 21.94 & 21.67 & 23.50 & 23.85 & \textbf{24.25} \\
MonoPRIO~\citep{monoprio} & 42.49 & 21.94 & 20.58 & 20.87 & 22.53 & 22.73 & \textbf{22.94} \\
\midrule
Seven-model mean & & 22.96 & 21.34 & 21.93 & 23.12 & 23.58 & \textbf{23.74}\\
\bottomrule
\end{tabular*}
\par\smallskip\begin{minipage}{\textwidth}\footnotesize
$\dagger$ LeAD is listed by its full released checkpoint (41.39M), including the training-only branch; the active inference count is 36.30M. The measured run had 41.33M resident parameters.
\end{minipage}
\end{table*}

\subsection{Evaluation Protocol}
All 3,769 KITTI validation images are evaluated under the 3,712-image training split~\citep{kitti,kittir40}, with official C++ Car 3D AP R40, Moderate, at IoU 0.70. Seven public checkpoints retain released weights and initialization. The 50M ceiling reflects the original compact-model resource target. KITTI Val participated in transform and analysis selection; these are development results.

The recipe and Car endpoint were fixed before the first external evaluation of FCOS3D R101+DCN checkpoint \texttt{8d806dc2}~\citep{fcos3d,nuscenes}. Its 54,949,986 parameters exceed the KITTI cohort's resource target. Evaluation covers 150 nuScenes scenes, 6,019 samples, and 36,114 camera images. Car AP averages ground-plane distance thresholds 0.5, 1, 2, and 4\,m~\citep{nuscenesdevkit}. Later budget, matching, and mechanism analyses are retrospective. No detector training or network forward was added for the mechanism follow-up.

Intervals use 4,096 paired cluster resamples of 45 KITTI drive IDs or 150 nuScenes scenes, retaining every image and each repeated occurrence of a sampled cluster. Official metrics are recomputed rather than averaging scene AP. KITTI means average detector differences within each common draw, preserving cross-detector scene covariance. Explicit occurrence-ID replication reproduces nuScenes AP to $3.33\times10^{-16}$. Intervals condition on the frozen cohort and protocol, not a population of independently sampled architectures. AP and AUC use 0--100 units; classwise intervals are exploratory and unadjusted for multiplicity.

\subsection{Extra Views Can Help Without Moving Boxes}
Strict three-view $mh$ improves all seven KITTI point estimates, averaging $+0.23$ AP $[0.09,0.39]$, with three individual intervals excluding zero. Association uses geometry, but the output change is confined to scores. Complete Mixed improves all seven point estimates by $+0.78$ $[0.13,1.30]$, despite each auxiliary view alone underperforming Native (Table~\ref{tab:main}). Adding reflection to $O+Z$ gains $0.62$ $[0.10,1.16]$; adding zoom to $O+F$ gives $0.16$ $[-0.24,0.54]$.

Factorial readouts distinguish 3D geometry, scores, and candidate inclusion (Appendix~\ref{app:mixed}). $E_{000}$ differs from Native by $+0.0019$ mean AP through fused rectangles; separately restoring native rectangles recovers Native exactly. Scoring gains $0.23$--$0.26$ with positive mean intervals in all four settings of the other factors. 3D geometry alone gives $+0.32$ $[-0.19,0.81]$. Candidate inclusion interacts with 3D geometry; these conditional effects do not define unique additive shares.

\subsection{Budget and Confidence Correspondence}
\begin{table*}[t]
\caption{\textbf{Fixed-box ranking: view budget and correspondence controls.} KITTI Car 3D AP R40, Moderate. All candidates retain native 2D and 3D boxes. $OF$ uses original plus reflection (two forwards); $OZF$ adds the $1.10\times$ zoom (three). B1 permutes auxiliary confidences across scenes within fixed strata while retaining native scores, support counts, and membership. True$-$B1 contrasts compare three-view WBF scoring with the seed-0 permutation; intervals are paired by driving sequence. The last column uses the complete 2D association variant; its association strategy also differs from dynamic 3D clustering.}
\label{tab:fixedbox_controls_main}\centering\small\setlength{\tabcolsep}{3pt}
\begin{tabular*}{\textwidth}{@{\extracolsep{\fill}}lrrrrrr@{}}
\toprule
Detector & Native & $OF$ & $OZF$ & B1 ($OZF$) & $OZF-$B1 [95\% CI] & 2D ($OZF$) \\
\midrule
MonoIA & 24.46 & 24.67 & 24.63 & 23.86 & $+0.77\;[+0.33,+1.12]$ & 24.61 \\
LeAD-M3D-X & 22.97 & 23.06 & 23.23 & 22.10 & $+1.13\;[+0.59,+1.55]$ & 22.80 \\
MonoDGP & 22.50 & 22.73 & 22.80 & 21.99 & $+0.81\;[+0.31,+1.35]$ & 22.55 \\
MonoDETR & 20.78 & 20.94 & 21.01 & 20.37 & $+0.64\;[+0.28,+0.99]$ & 20.94 \\
MonoCoP & 24.05 & 24.21 & 24.28 & 23.72 & $+0.57\;[+0.18,+0.83]$ & 24.24 \\
MonoCLUE & 24.05 & 24.12 & 24.23 & 23.62 & $+0.60\;[+0.20,+1.11]$ & 24.03 \\
MonoPRIO & 21.94 & 22.15 & 22.17 & 21.53 & $+0.65\;[+0.38,+1.10]$ & 22.11 \\
\midrule
KITTI mean & 22.96 & 23.13 & 23.19 & 22.45 & $+0.74\;[+0.42,+1.03]$ & 23.04 \\
\bottomrule
\end{tabular*}
\end{table*}

\begin{table*}[t]
\caption{\textbf{nuScenes results after velocity correction.} FCOS3D R101+DCN (54.95M). R0--R3 retain 421,566 native candidates and all non-score fields; 421,103 survive official filtering. All nonvelocity metrics and NDS reproduce exactly. TP errors are score-dependent averages: mATE is in m, mAVE in m/s, and mAOE in rad. Timings are the previously measured six-camera latency, not a new timing run. Per-camera passes: R0, one; R4, two; others, three. Bold marks the highest AP/NDS point estimates.}
\label{tab:nuscenes_main}\centering
{\fontsize{8.2}{9.6}\selectfont\setlength{\tabcolsep}{2.4pt}
\begin{tabular*}{\textwidth}{@{\extracolsep{\fill}}lrrrrrrrrr@{}}
\toprule
Readout & Car AP $\uparrow$ & mAP $\uparrow$ & NDS $\uparrow$ & mATE $\downarrow$ & mASE $\downarrow$ & mAOE $\downarrow$ & mAVE $\downarrow$ & mAAE $\downarrow$ & P50/P95 (ms)\\\midrule
R0 Native & 48.68 & 32.12 & 39.48 & 0.7539 & 0.2603 & 0.4864 & 1.0793 & 0.1574 & 298.47/345.87 \\
R1 Mean $m$ & 48.64 & 31.40 & 38.95 & 0.7581 & 0.2611 & 0.4943 & 1.0731 & 0.1616 & 956.83/1215.48 \\
R2 Support $s_0h$ & 48.74 & 31.58 & 39.34 & 0.7488 & 0.2608 & 0.4770 & 1.0774 & 0.1582 & 953.98/1211.69 \\
R3 WBF score $mh$ & 49.73 & 31.71 & 39.42 & 0.7464 & 0.2606 & 0.4762 & 1.0737 & 0.1605 & 959.79/1286.36 \\
\midrule
R4 Official Flip & 49.46 & \textbf{33.12} & \textbf{40.33} & 0.7411 & 0.2566 & 0.4702 & 1.0728 & 0.1554 & 551.76/601.95 \\
R5 Mixed & \textbf{50.45} & 32.08 & 39.29 & 0.7648 & 0.2615 & 0.4836 & 1.0513 & 0.1652 & 997.42/1290.35 \\
\bottomrule\end{tabular*}}
\end{table*}

On KITTI, member mean gains $0.14$ AP $[0.03,0.25]$ over native confidence; support applied to it adds $0.09$ $[0.05,0.15]$. Separately constructed two-view $O+F$ clusters already gain $0.16$ $[0.05,0.26]$. Adding zoom gives only $0.07$ $[-0.02,0.17]$; adding reflection to $O+Z$ gives $0.09$ $[0.02,0.19]$. Thus the third view's aggregate increment is not established over reflection.

B1 retains native scores, support, memberships, and boxes while shuffling auxiliary confidences across scenes within observable strata. The observed correspondence exceeds B1 by $0.74$ AP $[0.42,1.03]$, with positive intervals for all seven models (Table~\ref{tab:fixedbox_controls_main}). This measures assignment sensitivity within existing clusters. The permutation also degrades Native ordering; its gap is not an additional gain over Native. B2, which additionally disturbs within-bin native ordering, produces a larger gap. Clustering thresholds 0.30/0.50/0.70 yield gains 0.22/0.23/0.26, all with positive mean intervals. Leave-one-detector means range from 0.22 to 0.24.

On nuScenes, strict three-view scoring raises Car AP from 48.68 to 49.73, a gain of $1.05$ $[0.72,1.43]$. Two-view $O+F$ reaches 49.56, gaining $0.88$ $[0.68,1.14]$; the extra zoom adds $0.17$ $[-0.04,0.39]$. $O+Z$ alone loses 1.20 AP. The corresponding B1 gap is $+0.85$ $[0.68,1.07]$. The initial Car result therefore transfers, while the later budget comparison again favors restraint in attributing value to a third input.

\begin{figure*}[t]
\centering
\includegraphics[width=\textwidth]{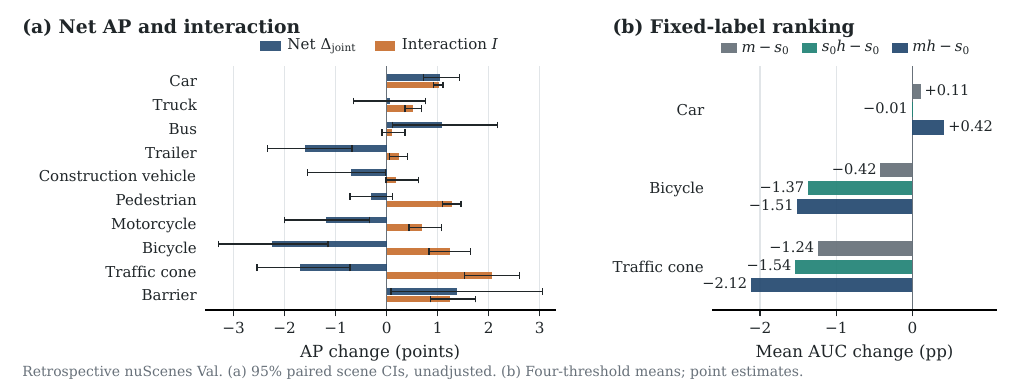}
\caption{\textbf{Positive score interaction does not imply better ranking or higher AP.} Retrospective nuScenes analysis. (a) Net fixed-box AP change and the four-score interaction, with directly paired scene intervals; non-Car intervals are exploratory. (b) Changes in fixed-native-label AUC, averaged over the four distance thresholds; these are point estimates without intervals. Car benefits from the joint score, whereas Bicycle and traffic cone lose pairwise ranking quality. AUC and official AP use different weighting and matching conventions.}
\label{fig:class_mechanism}
\end{figure*}

\subsection{Class Interaction and Actual Rank Changes}
\paragraph{Positive interactions coexist with negative net effects.}
All ten nuScenes class interaction estimates are positive; eight individual intervals exclude zero. The mAP interaction is $+0.86$ $[0.78,0.94]$, but net mAP changes by $-0.41$ $[-0.65,-0.16]$ (Figure~\ref{fig:class_mechanism}a). Four classes have positive net point changes. Bicycle loses $2.25$ AP despite interaction $+1.24$; traffic cone loses $1.69$ despite interaction $+2.06$. Their paired intervals appear in Appendix~\ref{app:ranking_mechanism}. In contrast, the KITTI mean interaction is $-0.02$ $[-0.04,+0.00]$, crossing zero before rounding. Positive interaction is not a cross-dataset regularity or a guarantee of net improvement.

\paragraph{The same score operations affect classes differently.}
With native official TP/FP labels fixed at each distance threshold, joint scoring changes mean AUC by $+0.42$ points for Car, $-1.51$ for Bicycle, and $-2.12$ for traffic cone. Bicycle loses $0.42$ with member mean; applying support to that mean loses another $1.09$, with negative changes at all four thresholds. Car gains $0.32$ from support-on-mean, concentrated at 0.5 and 1\,m. Support-on-native instead gives $-0.01$ mean AUC: its effects change sign across thresholds even though both endpoints round to 91.96. This demonstrates class-dependent ordering, without isolating visibility as its cause.

\paragraph{Rank position and matching identity are distinct.}
At 0.5\,m, no Car candidate changes its official TP/FP or GT identity across the four scoring rules, yet joint-score AUC improves by 1.23 points. At 4\,m, joint rescoring changes 1,490 Car candidates from FP to TP and 1,479 in reverse, and 302 retained TPs change GT. These counts describe matching reassignment, not additional detected objects or an AP attribution. Traffic cone further illustrates the metric distinction: support added to member mean increases official AP by 1.11 points but decreases fixed-label mean AUC by 0.88. Neither a net identity count nor global AUC alone explains AP. Appendix~\ref{app:ranking_mechanism} gives threshold-specific counts and pair-order changes.

\subsection{Does Reliability Indicate Useful Correction?}
\begin{table}[t]
\caption{\textbf{Greater support accompanies higher native quality and larger mean IoU updates under coarse stratification.} KITTI seven-model mean, three supports minus two. Reliability uses observable strata (minimum 10 records/group); update outcomes additionally stratify initial IoU (minimum 3). The estimands have different cohorts and units.}
\label{tab:reliability_main}\centering\small\setlength{\tabcolsep}{3pt}
\begin{tabular*}{\columnwidth}{@{\extracolsep{\fill}}lrr@{}}\toprule
Outcome & Difference & 95\% CI\\\midrule
Native qualification (pp) & $+6.96$ & $[3.24,9.79]$\\
Mean IoU update & $+0.0081$ & $[0.0050,0.0116]$\\
Rescue, $q_0<0.70$ (pp) & $-0.87$ & $[-2.55,0.42]$\\
Damage, $q_0\ge0.70$ (pp) & $-4.51$ & $[-12.92,1.20]$\\
\bottomrule\end{tabular*}
\end{table}

With native candidate--GT identities fixed, we distinguish original qualification, average IoU update, rescue of initially failing boxes, and damage to initially qualifying boxes. Observable strata use native score, predicted distance, and crop coverage; update comparisons additionally use six initial-IoU bins and score quintiles. Two-support records are also separated into $O+Z$ and $O+F$.

Three-support candidates have a $6.96$ percentage-point qualification advantage $[3.24,9.79]$ when common strata require ten records per group, covering 61.50\%. Under coarse initial-quality stratification, mean IoU update is larger by $0.0081$ $[0.0050,0.0116]$; all seven model point estimates are positive.

The threshold outcomes remain less decisive. The rescue-rate difference is $-0.87$ points $[-2.55,0.42]$ and the damage-rate difference $-4.51$ $[-12.92,1.20]$. These are different conditional populations, not a test that one signal is significant and another is absent. Update coverage is 74.25\% overall and only 56.27\% among initially qualifying boxes. Within the broad $q_0<0.50$ bin, three-support records still start 0.0438 IoU higher. Thus the mean-update association survives coarse stratification but not a claim of exact quality control or a validated update gate. Appendix~\ref{app:refinement_mechanism} reports the remaining imbalance and sparse strata.

\subsection{Association Procedure and Matched-Count Controls}
\begin{table}[t]
\caption{\textbf{The Car rescoring gain depends on association.} Fixed-box nuScenes $mh$ AP. Equal per-class, per-view counts are enforced only among anchor methods, using Val predictions without GT or AP. Dynamic WBF also changes coverage and support composition.}
\label{tab:association_main}\centering\small\setlength{\tabcolsep}{3pt}
\begin{tabular*}{\columnwidth}{@{\extracolsep{\fill}}lrrr@{}}\toprule
Association & Car & Bicycle & Cone\\\midrule
Native scores & 48.68 & 29.92 & 54.15\\
Dynamic WBF & 49.73 & 27.67 & 52.46\\
Anchor: 3D IoU & 48.62 & 27.18 & 51.46\\
Anchor: BEV IoU & 48.58 & 27.19 & 51.46\\
Anchor: center distance & 48.50 & 27.75 & 51.26\\
\bottomrule\end{tabular*}
\end{table}

KITTI's native-anchor 2D variant remains $+0.08$ AP $[-0.04,+0.20]$ above Native, although below dynamic 3D association. It changes both metric and assignment strategy and is not a symmetric replication of the nuScenes control. The latter fixes native anchors and one-to-one assignment across 3D IoU, BEV IoU, and ground-plane distance. Thresholds match anchor-3D's per-class, per-view counts using Val predictions without GT or AP. All outputs preserve native geometry and use $mh$.

At identical per-view counts, center distance lowers Car AP relative to anchor-3D by $0.12$ $[-0.21,-0.03]$. Bicycle's $+0.57$ $[-0.19,1.35]$ remains inconclusive and below Native; traffic cone does not recover. BEV effects are small. Equal counts do not fix pairing identity or the joint support distribution. Anchor-3D assigns three-view support to 14.78\% of Car, 2.52\% of Bicycle, and 2.73\% of cone anchors before official filtering.

Dynamic WBF reaches 49.73 Car AP, while anchor-3D reaches 48.62 versus Native's 48.68; the dynamic--anchor difference is $1.11$ $[0.91,1.31]$. Directly paired Anchor-3D minus Native is $-0.06$ $[-0.41,+0.34]$, which establishes neither improvement, degradation, nor equivalence. The external positive point gain is absent in this control, while the KITTI anchor variant retains a positive estimate. Dynamic and anchor coverage and support composition remain unmatched; their difference does not isolate pairing identity from confidence aggregation.

\subsection{Computational Cost and Evaluation Checks}
KITTI timing uses one RTX PRO 5000 72GB, FP32, batch one, twelve warm-ups, and sixty measured images. MonoIA's complete two-pass flip reaches 25.89 AP at 290.82 GFLOPs and 60.60\,ms P95; Mixed reaches 25.62 at 436.24 GFLOPs and 90.37\,ms. Parameter sharing does not imply efficiency.

nuScenes latency is per six-camera sample with eight warm-ups and fifty measured samples. Strict three-view scoring costs $3.22\times$ Native at median latency. Official Flip has 1.41 higher mAP, 0.91 higher NDS, and 408.03\,ms lower P50. Mixed exceeds Flip's Car AP by $0.99$ $[0.61,1.54]$ but loses $1.04$ mAP $[-1.48,-0.63]$ and 1.04 NDS points. NDS comparisons are point estimates. Flip improves all four non-velocity TP-error estimates over Native; Mixed raises Car AP while three worsen. These cross-class, score-dependent averages do not isolate recall or geometric correction~\citep{nuscenesdevkit}.

Even the reported localization errors can improve without moving a box. R3 retains all 421,566 native candidates, yet mATE changes from 0.7539 to 0.7464\,m and mAOE from 0.4864 to 0.4762\,rad. Official TP errors depend on the matches and recall levels selected by confidence ordering~\citep{nuscenesdevkit}. Their changes therefore describe the evaluated subset, rather than a physical correction to these fixed boxes. Together with AP, they motivate retaining candidate-level comparisons under fixed identities.

Coordinate checks bound projection errors by $1.66\times10^{-7}$\,px for KITTI reflection and $4.55\times10^{-13}$\,px for nuScenes O/Z/F. After correcting a cross-camera velocity-export error, we reevaluated all six pipelines: mAVE decreases by 0.25--0.27\,m/s, while non-velocity fields and metrics remain unchanged. NDS is unchanged because corrected mAVE still exceeds 1, making its velocity subscore $\max(0,1-\mathrm{mAVE})$ zero~\citep{nuscenesdevkit}. Appendices~\ref{app:paired_evaluation} and~\ref{app:reproducibility} give transformation and output-invariance checks.

\section{Limitations}
\label{sec:limitations}
KITTI development and retrospective controls remain subject to selection effects; shared-scene resampling does not remove them~\citep{cawley2010}. Initial external confirmation covers one detector and a declared Car endpoint. The new classwise intervals are not simultaneous guarantees. Association and support are observational, and coarse initial-quality strata retain imbalance. Fixed native labels also encode baseline duplicate resolution, so AUC is diagnostic rather than an alternative official metric.

Historical KITTI O/Z predictions lack per-frame runtime calibration tensors: their transformations can be reconstructed, but not checked against those tensors. Strict two-view latency and head-level Flip with a matched fixed-box control remain unmeasured. The study has no hidden-test or additional independent-detector confirmation. In particular, the KITTI--nuScenes comparison changes the dataset, detector, and AP definition together, so differences between their score interactions cannot be attributed to one of these factors. Selected unsuccessful learned scoring and local-refinement experiments appear in Appendix~\ref{app:explorations}.

\section{Conclusion}
\label{sec:conclusion}
Evaluate complete fusion and fixed-box rescoring together, and report how auxiliary predictions are associated. Dynamic WBF scoring improves the studied Car outputs; the external fixed-anchor control has no confirmed gain over Native. Positive score interaction coexists with harmful classwise ranking. Greater support accompanies better native quality and larger mean IoU updates without establishing a consistent rescue advantage. These findings distinguish confidence revision, geometric replacement, and coverage. Corrected full-validation evaluation confirms that official Flip offers higher nuScenes mAP and NDS at lower measured latency than three-view rescoring.

\label{main:end}
\clearpage
\section*{Impact Statement}
This work evaluates camera-based 3D perception. Extra inference consumes resources and can improve aggregate accuracy while harming previously correct predictions. Validation accuracy is not evidence of deployment readiness; safety-critical use requires representative conditions, latency constraints, and additional failure analysis.

\section*{AI Use Statement}
Generative AI tools assisted ideation, experimental workflows, analysis, literature review, mathematical exposition, drafting, and figure scripting. Numerical results come from the described experiment records; illustrations are distinguished from predictions. The author takes responsibility for the content, interpretation, and attribution.

\section*{Data and Implementation Availability}
The study uses public KITTI and nuScenes datasets and released detector checkpoints, subject to their respective terms. Analysis code and prediction caches have not yet been publicly released. Experimental procedures are specified in Section~\ref{sec:protocol} and the appendices.

\bibliography{references}
\bibliographystyle{icml2027}

\clearpage
\appendix
\onecolumn
% Five-page appendix: selected historical evidence and reported retrospective mechanism analyses.
\begingroup
\fontsize{9}{10.8}\selectfont
\section{Two- and Three-View Fixed-Box Scoring}
\label{app:followup}
Reported endpoints retain two-decimal precision; directly reported differences need not equal subtraction of rounded endpoints. KITTI uses Car AP3D R40 Moderate at IoU 0.70; nuScenes uses official distance-based Car AP. No values are pooled across datasets. OF, OZ, and OZF reconstruct clusters from their own inputs. Every native candidate is emitted once with all non-score fields fixed, without post-rescoring selection. Native $s_0$ reproduces the baseline under all inputs. All intervals use the same 4,096 scene-paired resamples.

\par\medskip\noindent\begin{minipage}{\textwidth}
\captionof{table}{Four score readouts under each budget. The Native column is $s_0$ for every input set; each remaining cell lists $m\,/\,s_0h\,/\,mh$, with $h=n/V$. The last row is a separate nuScenes Car experiment.}\label{tab:followup_budget_scores}
\centering\fontsize{8.7}{10.2}\selectfont\setlength{\tabcolsep}{2pt}
\begin{tabular*}{\textwidth}{@{\extracolsep{\fill}}lrrrr@{}}\toprule
Detector & Native & OF: $m/s_0h/mh$ & OZ: $m/s_0h/mh$ & OZF: $m/s_0h/mh$\\\midrule
MonoIA & 24.46 & 24.64 / 24.48 / 24.67 & 24.44 / 24.50 / 24.46 & 24.60 / 24.49 / 24.63\\
LeAD-M3D-X & 22.97 & 23.01 / 23.02 / 23.06 & 23.09 / 23.07 / 23.19 & 23.13 / 23.07 / 23.23\\
MonoDGP & 22.50 & 22.55 / 22.64 / 22.73 & 22.55 / 22.62 / 22.66 & 22.65 / 22.68 / 22.80\\
MonoDETR & 20.78 & 20.89 / 20.87 / 20.94 & 20.77 / 20.87 / 20.84 & 20.92 / 20.90 / 21.01\\
MonoCoP & 24.05 & 24.13 / 24.12 / 24.21 & 24.03 / 24.13 / 24.14 & 24.22 / 24.15 / 24.28\\
MonoCLUE & 24.05 & 24.04 / 24.13 / 24.12 & 24.21 / 24.16 / 24.31 & 24.08 / 24.20 / 24.23\\
MonoPRIO & 21.94 & 22.09 / 22.02 / 22.15 & 22.04 / 22.04 / 22.12 & 22.11 / 22.03 / 22.17\\
\midrule
KITTI mean & 22.96 & 23.05 / 23.04 / 23.13 & 23.02 / 23.05 / 23.10 & 23.10 / 23.07 / 23.19\\
\midrule
FCOS3D & 48.68 & 49.11 / 48.93 / 49.56 & 47.42 / 46.32 / 47.48 & 48.64 / 48.74 / 49.73\\
\bottomrule\end{tabular*}\end{minipage}\par

\par\medskip\noindent\begin{minipage}{\textwidth}
\captionof{table}{Selected direct $mh$ budget contrasts with 95\% paired intervals. Per-detector OF/OZF endpoints appear in the main text.}\label{tab:followup_budget_ci}
\centering\fontsize{8.7}{10.2}\selectfont\setlength{\tabcolsep}{2pt}
\begin{tabular*}{\textwidth}{@{\extracolsep{\fill}}lrrr@{}}\toprule
Experiment & OZ$-$Native & OZF$-$OF & OZF$-$OZ\\\midrule
KITTI mean & $+0.14\,[-0.01,+0.27]$ & $+0.07\,[-0.02,+0.17]$ & $+0.09\,[+0.02,+0.19]$\\
nuScenes Car & $-1.20\,[-1.61,-0.77]$ & $+0.17\,[-0.04,+0.39]$ & $+2.25\,[+1.97,+2.53]$\\
\bottomrule\end{tabular*}\end{minipage}\par

\paragraph{Budget interpretation.}
OF retains 70.39\% of the KITTI mean three-view point gain and 83.82\% of the nuScenes Car point gain. These are descriptive ratios; inference about another input uses the direct final-column contrasts. In nuScenes, OZF$-$OZ must be read alongside OZ's $-1.20$ AP change. A zero-crossing interval does not establish equivalence or optimality.

\par\smallskip\noindent\begin{minipage}{\textwidth}
\captionof{table}{nuScenes ten-class mAP by score and input budget. Two-view mAP differences are reported as point estimates. This expanded budget grid compares mAP; corrected NDS for the six main pipelines appears in Table~\ref{tab:nuscenes_main}.}\label{tab:followup_budget_overall}
\centering\fontsize{8.7}{10.2}\selectfont\setlength{\tabcolsep}{3pt}
\begin{tabular*}{\textwidth}{@{\extracolsep{\fill}}lrrrr@{}}\toprule
Inputs & $s_0$ & $m$ & $s_0h$ & $mh$\\\midrule
OF & 32.12 & 31.78 & 31.79 & 32.04\\
OZ & 32.12 & 31.34 & 30.62 & 30.92\\
OZF & 32.12 & 31.40 & 31.58 & 31.71\\
\bottomrule\end{tabular*}\end{minipage}\par

\subsection{Threshold and Detector Sensitivity}
\label{app:scoring_followup}
Each threshold reclusters O/Z/F; evaluation IoU remains 0.70. Rescoring triggers no filtering or top-$K$.

\par\medskip\noindent\begin{minipage}{\textwidth}
\captionof{table}{Mean fixed-native-box score contrasts at independently reconstructed clustering thresholds, with paired 95\% intervals.}\label{tab:scoring_threshold_compact}
\centering\fontsize{8.7}{10.2}\selectfont\setlength{\tabcolsep}{3pt}
\begin{tabular*}{\textwidth}{@{\extracolsep{\fill}}lrrr@{}}\toprule
Contrast & $\tau_c=0.30$ & $\tau_c=0.50$ & $\tau_c=0.70$\\\midrule
$mh-m$ & $+0.08\,[+0.05,+0.11]$ & $+0.09\,[+0.05,+0.15]$ & $+0.15\,[+0.05,+0.24]$\\
$s_0h-s_0$ & $+0.09\,[+0.06,+0.12]$ & $+0.11\,[+0.06,+0.17]$ & $+0.17\,[+0.07,+0.27]$\\
$mh-s_0$ & $+0.22\,[+0.10,+0.35]$ & $+0.23\,[+0.09,+0.39]$ & $+0.26\,[+0.07,+0.43]$\\
\bottomrule\end{tabular*}\end{minipage}\par
\paragraph{Other score controls.}
WBF exceeds maximum-member confidence by $0.14$ AP $[0.03,0.26]$. Support-only scoring ($n/3$, candidate-ID-hash ties) gives 11.55 AP versus Native's 22.96; three tie seeds span 0.09 mean AP. Threshold 0.70 adds $+0.02$ $[-0.03,+0.07]$ over 0.50. Leaving out one detector gives seven six-checkpoint mean gains of 0.22--0.24 AP, all with positive intervals; all seven unrounded interaction intervals cross zero. These checks concern the frozen cohort.

\clearpage
\section{Assignment, Matching, and Factorial Attribution}
\label{app:assignment}
B1 permutes auxiliary confidences and B2 final $mh$, using the strata in Section~\ref{sec:protocol}; both rerun official matching. Main-text contrasts use seed 0; seeds 1--4 give KITTI mean B1 AP 22.46--22.52 and B2 AP 21.11--21.23, versus nuScenes Car ranges 48.83--48.90 and 47.12--47.21.

\paragraph{Permutation feasibility and matching coverage.}
After adjacent-score-band merging, KITTI leaves 67/76,980 zoom members, 71/74,539 flip members, and 256/104,161 B2 candidates unchanged (0.09\%, 0.10\%, 0.25\%); nuScenes permutes all eligible members and candidates. KITTI's native-anchor 2D procedure raises auxiliary coverage from 82.45\% to 94.94\% and gives $+0.08$ AP $[-0.04,+0.20]$ versus Native, but $-0.15$ $[-0.21,-0.10]$ versus dynamic 3D matching. Metric and assignment strategy both change. The nuScenes 2D variant remains unmeasured because independent 2D boxes lack aligned cached IDs. Appendix~\ref{app:association_mechanism} fixes the anchor procedure while changing the metric.

\subsection{Conditional Effects in Complete Mixed}
\label{app:mixed}
The $E_{GSN}$ readouts fix clusters, weights, and fused 2D rectangles. $E_{111}$ reproduces Mixed. Fused rectangles make $E_{000}$ differ from Native by $+0.0019$ mean AP; separately restoring native rectangles recovers Native exactly.

\par\medskip\noindent\begin{minipage}{\textwidth}
\captionof{table}{KITTI Mixed readouts: native-containing 3D geometry $G$, scores $S$, and auxiliary-only inclusion $N$. All rows retain fused 2D rectangles, including $E_{000}$.}\label{tab:mixed_cells}
\centering\fontsize{8.7}{10.2}\selectfont\setlength{\tabcolsep}{3pt}
\begin{tabular*}{\textwidth}{@{\extracolsep{\fill}}lrrrrrrrr@{}}\toprule
Detector & $E_{000}$ & $E_{001}$ & $E_{010}$ & $E_{011}$ & $E_{100}$ & $E_{101}$ & $E_{110}$ & $E_{111}$\\\midrule
MonoIA & 24.46 & 24.87 & 24.63 & 25.09 & 25.50 & 25.41 & 25.74 & 25.62\\
LeAD-M3D-X & 22.97 & 23.27 & 23.24 & 23.56 & 23.05 & 23.37 & 23.33 & 23.66\\
MonoDGP & 22.50 & 23.04 & 22.80 & 23.35 & 23.25 & 23.18 & 23.59 & 23.52\\
MonoDETR & 20.79 & 20.67 & 21.03 & 20.92 & 21.08 & 20.94 & 21.31 & 21.15\\
MonoCoP & 24.05 & 23.87 & 24.28 & 24.09 & 24.36 & 24.83 & 24.61 & 25.06\\
MonoCLUE & 24.05 & 24.45 & 24.23 & 24.62 & 23.73 & 24.14 & 23.89 & 24.25\\
MonoPRIO & 21.94 & 22.42 & 22.17 & 22.65 & 22.05 & 22.56 & 22.37 & 22.94\\
\midrule
Mean & 22.96 & 23.23 & 23.20 & 23.47 & 23.29 & 23.49 & 23.55 & 23.74\\
\bottomrule\end{tabular*}\end{minipage}\par

\par\medskip\noindent\begin{minipage}{\textwidth}
\captionof{table}{Mean conditional effects and 95\% paired intervals. Fixed bits are $(S,N)$ for $G$, $(G,N)$ for $S$, and $(G,S)$ for $N$. The $G$ switch changes 3D geometry only. These are not uniquely additive contribution shares.}\label{tab:mixed_conditional_ci}
\centering\fontsize{8.7}{10.2}\selectfont\setlength{\tabcolsep}{3pt}
\begin{tabular*}{\textwidth}{@{\extracolsep{\fill}}lrrr@{}}\toprule
Fixed & 3D geometry $G$ & Scores $S$ & Extra candidates $N$\\\midrule
00 & $+0.32\,[-0.19,+0.81]$ & $+0.23\,[+0.09,+0.39]$ & $+0.26\,[+0.01,+0.42]$\\
01 & $+0.26\,[-0.22,+0.76]$ & $+0.24\,[+0.10,+0.40]$ & $+0.27\,[+0.01,+0.43]$\\
10 & $+0.35\,[-0.19,+0.83]$ & $+0.26\,[+0.09,+0.41]$ & $+0.20\,[-0.01,+0.38]$\\
11 & $+0.27\,[-0.23,+0.79]$ & $+0.25\,[+0.10,+0.42]$ & $+0.19\,[-0.01,+0.40]$\\
\bottomrule\end{tabular*}\end{minipage}\par
The 28 factorial and 63 threshold contrasts are dependent and do not assign unique additive contributions.

\subsection{Output Invariance and Paired Evaluation}
\label{app:paired_evaluation}
\paragraph{Score intervention.}
R0--R3 retain the same 421,566 post-NMS/top-$K$ native candidates. Rowwise checks confirm identical IDs and all non-score fields: classes, geometry, velocities, and attributes. Only confidence changes, without further selection. Official filtering retains 421,103 candidates; matching is recomputed for each score rule.

\paragraph{Velocity correction.}
A separate before--after check covers six pipelines and 2,847,435 outputs. IDs, counts, order, confidence, and every other non-velocity field are unchanged. R4/R5 identities are uniquely recovered. Independent velocity reconstruction agrees within $5.33\times10^{-14}$\,m/s, and all 86 non-velocity metrics per pipeline reproduce exactly (Appendix~\ref{app:reproducibility}).

The Anchor contrast uses 4,096 common draws from 150 scenes (seed 20261211), with thresholds and calibration fixed. Each scene occurrence duplicates predictions and GT under a unique ID, preventing overwrite or cross-copy matching. AP is recomputed before differencing and taking paired percentiles. Ranking-event accumulation reproduces both AP arrays exactly; explicit replication agrees within $3.33\times10^{-16}$ AP.

\paragraph{Coordinate checks.}\label{app:coordinate_checks}
KITTI reflection projection/inverse errors are at most $1.66\times10^{-7}/1.59\times10^{-7}$\,px. Missing historical O/Z calibration tensors limit checks to reconstructed transforms. nuScenes O/Z/F projection errors are below $4.55\times10^{-13}$\,px and reflected-corner differences below $8.67\times10^{-7}$\,m; camera-local reflection checks pass.

\clearpage
\section{nuScenes Classwise Interaction, Ranking, and Matching Identity}
\label{app:nuscenes}\label{app:ranking_mechanism}
FCOS3D R101+DCN checkpoint \texttt{8d806dc2} evaluates 150 scenes, 6,019 samples, and 36,114 physical-camera images. R0--R3 use $s_0/m/s_0h/mh$ on the same 421,566 native candidates; 421,103 remain after official filtering. The retrospective analyses below add no training or network forwards. Classwise intervals are direct scene-paired 95\% intervals, exploratory and unadjusted for multiplicity. AP and AUC use 0--100 units.

\par\medskip\noindent\begin{minipage}{\textwidth}
\captionof{table}{Native AP and all ten classwise score contrasts: $\Delta_m=\mathrm{AP}(m)-\mathrm{AP}(s_0)$, $\Delta_h=\mathrm{AP}(s_0h)-\mathrm{AP}(s_0)$, $\Delta_{\rm joint}=\mathrm{AP}(mh)-\mathrm{AP}(s_0)$. Interaction $\mathcal I=\mathrm{AP}(mh)-\mathrm{AP}(m)-\mathrm{AP}(s_0h)+\mathrm{AP}(s_0)$ measures AP-scale non-additivity.}\label{tab:mechanism_interaction}\label{tab:nuscenes_classwise_full}\label{tab:nuscenes_classwise_ci}
\centering\fontsize{8.7}{10.2}\selectfont\setlength{\tabcolsep}{3pt}
\begin{tabular*}{\textwidth}{@{\extracolsep{\fill}}lrrrrr@{}}\toprule
Class / metric & Native & $\Delta_m$ & $\Delta_h$ & $\Delta_{\rm joint}$ [95\% CI] & $\mathcal I$ [95\% CI]\\\midrule
Car & 48.68 & $-0.04$ & $+0.06$ & $+1.05\,[+0.72,+1.43]$ & $+1.03\,[+0.92,+1.11]$\\
Truck & 23.55 & $+0.00$ & $-0.45$ & $+0.07\,[-0.65,+0.76]$ & $+0.51\,[+0.36,+0.68]$\\
Bus & 31.34 & $+0.37$ & $+0.60$ & $+1.09\,[+0.11,+2.17]$ & $+0.11\,[-0.09,+0.36]$\\
Trailer & 11.52 & $-0.41$ & $-1.42$ & $-1.59\,[-2.34,-0.68]$ & $+0.24\,[+0.06,+0.41]$\\
Construction vehicle & 5.68 & $-0.05$ & $-0.84$ & $-0.70\,[-1.55,-0.02]$ & $+0.19\,[-0.01,+0.62]$\\
Pedestrian & 41.10 & $-1.07$ & $-0.52$ & $-0.31\,[-0.72,+0.11]$ & $+1.28\,[+1.10,+1.46]$\\
Motorcycle & 29.74 & $-0.82$ & $-1.06$ & $-1.18\,[-2.00,-0.34]$ & $+0.70\,[+0.44,+1.08]$\\
Bicycle & 29.92 & $-1.54$ & $-1.95$ & $-2.25\,[-3.30,-1.15]$ & $+1.24\,[+0.83,+1.64]$\\
Traffic cone & 54.15 & $-2.81$ & $-0.94$ & $-1.69\,[-2.54,-0.72]$ & $+2.06\,[+1.53,+2.61]$\\
Barrier & 45.57 & $-0.92$ & $+1.06$ & $+1.38\,[+0.09,+3.06]$ & $+1.24\,[+0.86,+1.74]$\\\midrule
Ten-class mAP & 32.12 & $-0.73$ & $-0.55$ & $-0.41\,[-0.65,-0.16]$ & $+0.86\,[+0.78,+0.94]$\\
\bottomrule\end{tabular*}\end{minipage}\par

All ten interaction point estimates are positive; only four classwise joint AP changes are positive. A positive interaction therefore does not imply improvement over Native. The KITTI mean interaction is $-0.02$ $[-0.04,+0.00]$, crossing zero before rounding. Neither interaction establishes statistical independence or causation.

\par\medskip\noindent\begin{minipage}{\textwidth}
\captionof{table}{Fixed-label ranking: equal-weight mean AUC over 0.5/1/2/4\,m. At each threshold, labels are fixed by official $s_0$ matching after official filtering. The last column counts beneficial/harmful/net changes for $mh-s_0$, as percentages of all fixed TP$\times$FP pairs; ties contribute one half. Net changes equal unrounded AUC differences.}\label{tab:mechanism_auc}
\centering\fontsize{8.7}{10.2}\selectfont\setlength{\tabcolsep}{2.5pt}
\begin{tabular*}{\textwidth}{@{\extracolsep{\fill}}lrrrrrrr@{}}\toprule
Class & $s_0$ & $m$ & $s_0h$ & $mh$ & $m-s_0$ & $mh-m$ & Beneficial / harmful / net\\\midrule
Car & 91.96 & 92.07 & 91.96 & 92.39 & $+0.11$ & $+0.32$ & $2.55/2.13/+0.42$\\
Bicycle & 86.05 & 85.63 & 84.68 & 84.54 & $-0.42$ & $-1.09$ & $2.73/4.23/-1.51$\\
Traffic cone & 90.03 & 88.79 & 88.49 & 87.91 & $-1.24$ & $-0.88$ & $2.56/4.68/-2.12$\\
\bottomrule\end{tabular*}\end{minipage}\par

\par\medskip\noindent\begin{minipage}{\textwidth}
\captionof{table}{Adding support to the member mean: fixed-label $\mathrm{AUC}(mh)-\mathrm{AUC}(m)$ at each official distance threshold (percentage points). Each threshold has its own Native-derived labels.}\label{tab:mechanism_auc_thresholds}
\centering\fontsize{8.7}{10.2}\selectfont\setlength{\tabcolsep}{3pt}
\begin{tabular*}{\textwidth}{@{\extracolsep{\fill}}lrrrr@{}}\toprule
Class & 0.5\,m & 1\,m & 2\,m & 4\,m\\\midrule
Car & $+0.94$ & $+0.59$ & $+0.13$ & $-0.38$\\
Bicycle & $-0.20$ & $-0.75$ & $-1.39$ & $-2.03$\\
Traffic cone & $+0.26$ & $-0.83$ & $-1.41$ & $-1.55$\\
\bottomrule\end{tabular*}\end{minipage}\par

Bicycle's loss already appears with member mean, and adding support lowers AUC at all four thresholds. The Car $mh-m$ values above differ from the joint $mh-s_0$ contrast, which is $+1.23/+0.83/+0.17/-0.54$ at 0.5/1/2/4\,m. Car $s_0h-s_0$ averages $-0.01$ despite both endpoints rounding to 91.96. For cones, support recovers 1.11 official AP while lowering fixed-label mean AUC by 0.88. Official AP recomputes matches and weights ranking differently.

\par\medskip\noindent\begin{minipage}{\textwidth}
\captionof{table}{Official re-matching changes for joint scoring $mh-s_0$, separated by distance threshold. Cells list FP$\to$TP / TP$\to$FP / still-TP with changed GT. The sum may count one candidate at several thresholds; it is not a unique-object count or geometric rescue/damage.}\label{tab:mechanism_identity}
\centering\fontsize{8.7}{10.2}\selectfont\setlength{\tabcolsep}{2pt}
\begin{tabular*}{\textwidth}{@{\extracolsep{\fill}}lrrrrr@{}}\toprule
Class & 0.5\,m & 1\,m & 2\,m & 4\,m & Sum over thresholds\\\midrule
Car & 0/0/0 & 3/3/0 & 306/307/54 & 1,490/1,479/302 & 1,799/1,789/356\\
Bicycle & 2/2/0 & 23/23/2 & 76/76/7 & 111/111/21 & 212/212/30\\
Traffic cone & 400/401/24 & 996/1,006/122 & 1,553/1,549/405 & 1,918/1,919/812 & 4,867/4,875/1,363\\
\bottomrule\end{tabular*}\end{minipage}\par

At 0.5\,m, Car has no identity changes under any of the five contrasts, while $mh-s_0$ raises fixed-label AUC by 1.23 points. Reordering the same TP and FP identities can change ranking quality.

\clearpage
\section{Native Reliability and Conditional Refinement on KITTI}
\label{app:refinement_mechanism}
Diagnostic candidate--GT identities use same-class, one-to-one 2D IoU $\geq0.50$ matching, distinct from official AP matching. Eligible Car GT has box height $>25$\,px, truncation $\leq0.30$, and occlusion $\leq1$; candidate height is $\geq25$\,px. Each candidate's $q_0$ and $q_F$ use the same GT; qualification is $q_0\geq0.70$.

Qualification uses 64,978 eligible candidates: 52,491 fixed-GT matches, 9,450 unassociated candidates, and 3,037 duplicates; 39,183 others are ignored. Unassociated and duplicate candidates are unqualified but excluded from $\Delta$IoU, rescue, and damage analyses. Those analyses use fixed-GT matches only, without zero-filling unmatched updates.

Reliability controls native score, distance, and crop coverage. Pooled, O+Z, and O+F comparisons apply eligibility separately; their three-support references can overlap and are not a partition. Effects and coverage average models equally; $n_2/n_3$ sum model--candidate records. The historical 3.39-point estimate required all 1/2/3-support groups per stratum, whereas the current comparison requires only two and three.

\par\smallskip\noindent\begin{minipage}{\textwidth}
\captionof{table}{Native qualification difference: three-support minus two-support at minima 1 and 10. Minima 3/5/20 were not evaluated for qualification sensitivity. The rules select different cohorts; effects apply to retained strata.}\label{tab:mechanism_reliability}
\centering\fontsize{8.7}{10.2}\selectfont\setlength{\tabcolsep}{3pt}
\begin{tabular*}{\textwidth}{@{\extracolsep{\fill}}lrrrr@{}}\toprule
Two-support group & Minimum & Retained $n_2/n_3$ & Coverage & Qualification difference, pp [95\% CI]\\\midrule
O+Z and O+F pooled & 1 & 8,793 / 43,507 & 92.68\% & $+13.85\,[+8.90,+17.55]$\\
 & 10 & 7,898 / 26,707 & 61.50\% & $+6.96\,[+3.24,+9.79]$\\
O+Z & 1 & 5,444 / 39,921 & 85.96\% & $+12.87\,[+8.29,+16.57]$\\
 & 10 & 4,881 / 22,224 & 51.18\% & $+5.58\,[+1.56,+9.14]$\\
O+F & 1 & 3,349 / 39,551 & 84.04\% & $+13.08\,[+5.83,+16.82]$\\
 & 10 & 2,692 / 17,989 & 40.44\% & $+4.61\,[+1.09,+7.98]$\\
\bottomrule\end{tabular*}\end{minipage}\par

\paragraph{Conditional geometric changes.}
The update comparison additionally stratifies by six initial-IoU bands, native-score quintile, and predicted distance; each group needs at least three records per stratum. Initial-IoU bands are $[0,.50)$, $[.50,.60)$, $[.60,.70)$, $[.70,.80)$, $[.80,.90)$, and $[.90,1]$. Rescue is evaluated among initially unqualified boxes and damage among initially qualified boxes.

\par\smallskip\noindent\begin{minipage}{\textwidth}
\captionof{table}{Conditional update differences: three-support minus two-support. Counts and coverage refer to all initial qualities. Rescue rates condition on $q_0<.70$ and damage rates on $q_0\geq.70$; both use percentage points. $\Delta$IoU is the mean update relative to each native box. All brackets are 95\% paired intervals.}\label{tab:mechanism_refinement}
\centering\fontsize{8.7}{10.2}\selectfont\setlength{\tabcolsep}{2pt}
\begin{tabular*}{\textwidth}{@{\extracolsep{\fill}}lrrrrr@{}}\toprule
Two-support & Retained $n_2/n_3$ & Coverage & Rescue difference & Damage difference & $\Delta$IoU difference\\\midrule
Pooled & 4,914 / 32,007 & 74.25\% & $-0.87\,[-2.55,+0.42]$ & $-4.51\,[-12.92,+1.20]$ & $+.0081\,[+.0050,+.0116]$\\
O+Z & 2,839 / 26,406 & 61.59\% & $-0.70\,[-3.21,+1.34]$ & $-1.75\,[-10.98,+6.48]$ & $+.0073\,[+.0031,+.0106]$\\
O+F & 1,887 / 22,466 & 52.21\% & $+0.30\,[-0.74,+1.83]$ & $-12.27\,[-28.19,+3.44]$ & $+.0118\,[+.0048,+.0184]$\\
\bottomrule\end{tabular*}\end{minipage}\par

Three-support candidates have a larger mean IoU update, but the aggregate rescue and damage intervals cross zero. Coarse initial-quality control is incomplete: within $q_0<.50$, standardized initial means are $.2322\pm.1601$ (two support) and $.2760\pm.1545$ (three), leaving a $0.0438$ gap. The corresponding update difference is $+.0112$ $[+.0055,+.0174]$; it may retain initial-quality dependence. The sparsest pooled $[.90,1]$ stratum retains only 3/64 records and 9.97\% coverage, so no seven-model effect is reported there. These associations do not establish support count as a geometry-update gate.

\par\smallskip\noindent\begin{minipage}{\textwidth}
\captionof{table}{Per-model three-support minus pooled two-support effects. Qualification uses the minimum-ten reliability strata; update coverage and effects use the initial-quality-controlled strata. Rate differences are percentage points; brackets are 95\% paired intervals.}\label{tab:mechanism_refinement_models}
\centering\fontsize{8.7}{10.2}\selectfont\setlength{\tabcolsep}{2pt}
\begin{tabular*}{\textwidth}{@{\extracolsep{\fill}}lrrrrr@{}}\toprule
Detector & Qualification difference & Coverage & Rescue difference & Damage difference & $\Delta$IoU difference\\\midrule
MonoIA & $+3.77\,[-0.37,+8.24]$ & 70.17\% & $-2.13\,[-8.47,+2.70]$ & $+4.41\,[-4.17,+9.71]$ & $+.0079\,[+.0012,+.0129]$\\
LeAD-M3D-X & $+2.39\,[-0.93,+5.69]$ & 52.51\% & $-0.79\,[-6.29,+1.98]$ & $-9.14\,[-38.27,+13.03]$ & $+.0108\,[-.0009,+.0215]$\\
MonoDGP & $+6.80\,[+0.93,+14.57]$ & 92.66\% & $-1.19\,[-4.41,+2.46]$ & $-1.24\,[-20.07,+6.08]$ & $+.0072\,[+.0008,+.0151]$\\
MonoDETR & $+10.65\,[+4.48,+15.74]$ & 61.80\% & $+0.85\,[-1.17,+3.51]$ & $-10.75\,[-35.43,+7.78]$ & $+.0069\,[+.0007,+.0149]$\\
MonoCoP & $+7.67\,[-0.31,+14.17]$ & 71.56\% & $+0.44\,[-1.90,+3.35]$ & $-9.17\,[-53.26,+11.13]$ & $+.0091\,[+.0014,+.0249]$\\
MonoCLUE & $+5.54\,[-1.10,+11.83]$ & 77.81\% & $-0.51\,[-2.45,+2.15]$ & $-1.45\,[-9.06,+6.74]$ & $+.0049\,[-.0032,+.0133]$\\
MonoPRIO & $+11.92\,[+6.69,+17.43]$ & 93.23\% & $-2.78\,[-5.71,+0.78]$ & $-4.23\,[-9.78,+5.34]$ & $+.0097\,[+.0000,+.0140]$\\
\bottomrule\end{tabular*}\end{minipage}\par

\paragraph{Historical explorations.}\label{app:explorations}
Separate historical studies report four-seed WBF gains of $0.71$ AP $[0.07,1.30]$ and $1.41$ $[0.88,1.81]$ for 49.12M/72.48M prototypes. Two-seed MonoDGP body-frame supervision gains $1.28$ $[0.31,2.18]$ but changes to $-1.58$ under a stronger baseline with augmentation/decay changes. Frozen-MonoIA original-only/multi-observation calibration reaches 24.65/24.42 AP; disagreement-window refinement trails ordinary windows by $0.37$ $[0.02,0.84]$.

\clearpage
\section{Controlled Association and Implementation Details}
\label{app:association_mechanism}
The nuScenes anchor schemes share same-class one-to-one assignment and stable-ID tie-breaking. Thresholds use unlabeled Val predictions to match per-class Z/F counts across anchor 3D IoU, BEV IoU, and ground-plane distance. Dynamic WBF coverage is not matched to these procedures; association, coverage, and support composition remain coupled.

\par\medskip\noindent\begin{minipage}{\textwidth}
\captionof{table}{Strict $mh$ AP under controlled association. Paired differences use unrounded scores: Car BEV$-$3D is $-0.03$, although displayed endpoints subtract to $-0.04$.}\label{tab:mechanism_association}
\centering\fontsize{8.7}{10.2}\selectfont\setlength{\tabcolsep}{2pt}
\begin{tabular*}{\textwidth}{@{\extracolsep{\fill}}lrrrrrrr@{}}\toprule
Class & Native & Dynamic & Anchor-3D & Anchor-BEV & BEV$-$3D [95\% CI] & Anchor-Distance & Distance$-$3D [95\% CI]\\\midrule
Car & 48.68 & 49.73 & 48.62 & 48.58 & $-0.03\,[-0.07,+0.01]$ & 48.50 & $-0.12\,[-0.21,-0.03]$\\
Bicycle & 29.92 & 27.67 & 27.18 & 27.19 & $+0.01\,[-0.23,+0.28]$ & 27.75 & $+0.57\,[-0.19,+1.35]$\\
Traffic cone & 54.15 & 52.46 & 51.46 & 51.46 & $+0.00\,[-0.13,+0.15]$ & 51.26 & $-0.20\,[-0.42,+0.00]$\\
\bottomrule\end{tabular*}\end{minipage}\par

Dynamic minus Anchor-3D is $+1.11$ $[0.91,1.31]$ for Car, $+0.49$ $[-0.04,1.05]$ for Bicycle, and $+1.00$ $[0.53,1.48]$ for cones. Direct Car Anchor-3D$-$Native is $-0.059688$ $[-0.407423,+0.343099]$, establishing neither improvement nor equivalence. The cone Distance$-$3D upper endpoint is $+0.00470$; Bicycle remains 2.16 AP below Native.

\par\medskip\noindent\begin{minipage}{\textwidth}
\captionof{table}{Anchor thresholds and link changes. Counts are identical across anchor rules within each class, not matched to dynamic WBF. Support lists 1/2/3-view percentages. Lost links are anchor-3D pairs absent under the alternative rule. Distance thresholds are in meters.}\label{tab:mechanism_association_counts}
\centering\fontsize{8.7}{10.2}\selectfont\setlength{\tabcolsep}{2pt}
\begin{tabular*}{\textwidth}{@{\extracolsep{\fill}}llrrrr@{}}\toprule
Class (native count) & Rule & Z/F thresholds & Z/F matches & Support (\%) & Lost 3D links Z/F\\\midrule
Car (151,074) & 3D IoU & .50000/.50000 & 38,568/68,375 & 43.99/41.23/14.78 & 0/0\\
 & BEV IoU & .54509/.53419 & 38,568/68,375 & 43.75/41.70/14.54 & 3,264/4,030\\
 & Distance & .73678/.65839 & 38,568/68,375 & 43.06/43.10/13.84 & 10,886/13,560\\
Bicycle (7,553) & 3D IoU & .50000/.50000 & 624/1,532 & 73.97/23.51/2.52 & 0/0\\
 & BEV IoU & .53632/.53057 & 624/1,532 & 73.90/23.65/2.45 & 61/143\\
 & Distance & .17037/.13516 & 624/1,532 & 74.12/23.22/2.66 & 285/700\\
Traffic cone (47,079) & 3D IoU & .50000/.50000 & 3,613/13,471 & 66.44/30.84/2.73 & 0/0\\
 & BEV IoU & .56191/.53792 & 3,613/13,471 & 66.41/30.90/2.69 & 391/1,317\\
 & Distance & .08312/.09577 & 3,613/13,471 & 66.49/30.74/2.78 & 847/2,774\\
\bottomrule\end{tabular*}\end{minipage}\par

\subsection{Coordinate Transformations and Metric Verification}
\label{app:reproducibility}
nuScenes evaluation uses devkit 1.2.0 and \texttt{detection\_cvpr\_2019}. The checks operate on frozen predictions.

\paragraph{Velocity export.}
The old exporter selected reference-camera $(v_x,v_y)$ instead of $(v_x,v_z)$, discarding forward velocity. We recover each source-camera vector by candidate ID and export
\begin{equation}
 \mathbf v_{\mathrm{global},xy}
 =\Pi_{xy}R_{\mathrm{ego}\to\mathrm{global}}R_{\mathrm{camera}\to\mathrm{ego}}
 (v_x,0,v_z)^\top,
 \label{eq:velocity_export}
\end{equation}
using the source camera's archived rotations; $\Pi_{xy}$ selects global planar components. R4 uses cached head-level Flip velocities; R5 uses its original cluster representative.

The \href{https://download.openmmlab.com/mmdetection3d/v0.1.0_models/fcos3d/fcos3d_r101_caffe_fpn_gn-head_dcn_2x8_1x_nus-mono3d_finetune/fcos3d_r101_caffe_fpn_gn-head_dcn_2x8_1x_nus-mono3d_finetune_20210717_095645.log.json}{official log linked to checkpoint \texttt{8d806dc2}} reports mAVE 1.3318 at epoch 12 under MMDetection3D \texttt{0.15.0+deeb495}, with old \texttt{[:2]} indexing. The displayed value differs from our historical 1.3316 by 0.0002\,m/s; the cause was not isolated. PR \#1049 corrected the indexing to \texttt{[0::2]}~\citep{mmdet3dvelocity}. Our corrected export gives 1.0793.

Complete 3D rotations are path-consistent. The reference export extracts $x,z$ and reconstructs $(v_x,0,v_z)$ after NMS; discarding intermediate camera-$y$ can make this projected route differ from direct rotation.

Appendix~\ref{app:paired_evaluation} verifies unchanged non-velocity outputs. mAVE falls by 0.2523--0.2689\,m/s (Table~\ref{tab:nuscenes_main}); all corrected values exceed one, so the velocity subscore $\max(0,1-\mathrm{mAVE})$ stays zero and NDS is unchanged~\citep{nuscenesdevkit}.

\par\medskip\noindent\begin{minipage}{\textwidth}
\captionof{table}{Magnitude of velocity correction, $\|v_{\rm corrected}-v_{\rm historical}\|_2$ in m/s, over all outputs. This is not error against GT. R0--R3 counts are per pipeline; their distributions coincide.}\label{tab:velocity_correction}
\centering\fontsize{8.7}{10.2}\selectfont\setlength{\tabcolsep}{3pt}
\begin{tabular*}{\textwidth}{@{\extracolsep{\fill}}lrrrrrr@{}}\toprule
Pipeline & Outputs & Median & P95 & P99 & Maximum & $>0.1$ m/s\\\midrule
R0--R3 (each) & 421,566 & 0.0284 & 1.7868 & 7.5744 & 20.0137 & 21.47\%\\
R4 & 394,032 & 0.0280 & 1.9240 & 7.7373 & 19.5701 & 21.31\%\\
R5 & 767,139 & 0.0290 & 1.2621 & 7.0089 & 20.8044 & 21.79\%\\
\bottomrule\end{tabular*}\end{minipage}\par

\endgroup

\end{document}